%% file: root.tex
\documentclass[letterpaper,10pt,conference]{ieeeconf}
\IEEEoverridecommandlockouts
\usepackage[T1]{fontenc}
\usepackage{amsmath,amssymb}
\usepackage{graphicx,booktabs}
\usepackage[hidelinks]{hyperref}
\hypersetup{pdftitle={Beyond Representation Collapse: How Action Learning Reshapes JEPA Features for Robot Manipulation}}
\graphicspath{{figures/}}
\newcommand{\base}{Base}

\newcommand{\sigreg}{SIGReg}
\newcommand{\suite}{LIBERO-10}
\title{\LARGE\bfseries Beyond Representation Collapse: How Action\\
Learning Reshapes JEPA Features for Robot Manipulation}
\input{byline.tex}

\begin{document}
\maketitle
\thispagestyle{empty}
\pagestyle{empty}

\begin{abstract}
Representation collapse is a central challenge in
training joint-embedding predictive architectures (JEPAs).
LeWorldModel (LeWM) uses sketched isotropic Gaussian regularization
(SIGReg) to prevent collapse. Whether a closer Gaussian match
yields more useful visual features for manipulation remains
unclear. We study a compact LeWM variant pretrained on robot
demonstrations. Across four adaptation settings, neither a closer
Gaussian match nor higher effective rank consistently predicts
better control. Retaining SIGReg during fine-tuning improves the
match but lowers success in all three training runs. Paired
trials on three tasks indicate that projector adaptation mainly affects
contact, whereas full adaptation mainly improves completion after contact.
To adapt the visual encoder end-to-end, we design a compact action head that combines consecutive observations with a separate task token and decodes
action chunks through a conditional mixer. Training the 17M-parameter base policy end-to-end raises mean success on 40 LIBERO tasks from
54.77\% with frozen features to 86.82\%, compared with 83.08\% for
OFT-style regression (58M) and 81.13\% for flow matching (83M).
With history and gripper readers, the full policy achieves 91.54\% under the main protocol and 95.25\% in a separate full-data experiment.
On three Piper tasks, it succeeds in 101 of 120 trials versus 83 for a PSG-JEPA baseline.
\end{abstract}


\section{Introduction}
Joint-embedding predictive architectures (JEPAs) learn visual
representations by predicting features of unseen image regions
or future frames~\cite{ijepa,vjepa}. A predictor can solve this
task trivially if the encoder maps every image to the same
vector. LeWorldModel (LeWM)~\cite{lewm} prevents trivial collapse
with sketched isotropic Gaussian regularization (SIGReg), which
matches random projections of the features to a Gaussian
reference~\cite{lejepa}.

World models use latent predictions to plan actions that reach
a goal~\cite{lewm,vjepa2}. Can a policy learn to act directly
from the same features? Consider a gripper approaching a bowl.
If the fingers straddle the rim, the gripper can close. If both
lie outside, the arm must move first. Closing too early changes
what the policy observes next~\cite{dagger}. Matching the feature
distribution across images does not ensure that the policy can
distinguish these two grasp configurations.

\begin{figure}[t]
  \centering
  \includegraphics[width=\columnwidth]{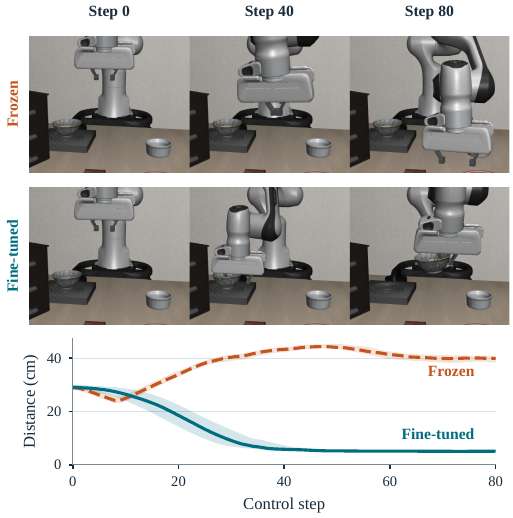}
  \caption{Picking up the black bowl on the stove (Spatial 7).
  Top: paired trajectories rendered from logged states for the
  first official start, with identical viewpoint and crop.
  Bottom: median and interquartile range of end-effector to bowl
  distance before each command over 50 matched starts for one
  training--evaluation seed pair. All trials reach step 80.}
  \label{fig:approach}
\end{figure}

Figure~\ref{fig:approach} illustrates the problem on a LIBERO
bowl retrieval task~\cite{libero}. Neighbors in the frozen
feature space accurately predict progress through a demonstration.
Yet the frozen policy misses the bowl in all 50 trials.
With the same starts and head architecture, the fine-tuned
policy reaches it every time. At step 80 in Fig.~\ref{fig:approach},
only the fine-tuned policy has lifted the bowl.

We pretrain a compact LeWM variant on the same demonstrations
used for imitation, adding physical supervision as in
PSG-JEPA~\cite{psg}.
Visual adaptation can improve manipulation~\cite{corp}, but
which feature changes accompany that gain? We give
the action head a separate task token so it can select different
commands for the same scene under different goals. Holding
this architecture fixed, we vary which visual layers receive
action gradients and separately test whether retaining SIGReg
helps. We compare changes in feature geometry with the robot's
ability to reach, lift and place the target.

Our contributions are threefold.
\begin{itemize}
\item We show that a closer Gaussian match under SIGReg does
not guarantee better manipulation. Matched trials show that
frozen features can track progress even when the policy misses
the target, and that projector adaptation mainly affects contact,
whereas full adaptation mainly improves completion after contact.
\item We design a compact action head and train it jointly with
the encoder to predict action chunks from two observations and
a task token.
\item On LIBERO, our compact base policy achieves higher mean success
than the larger OFT-style and flow matching models. On each of three
Piper tasks, the full policy completes more trials than the PSG-JEPA
baseline.
\end{itemize}

\section{Related Work}

\subsection{Collapse Geometry and Control}
Variance and covariance penalties discourage collapse~\cite{vicreg},
whereas isotropic Gaussian matching in LeJEPA addresses it~\cite{lejepa}.
Dimensional collapse can persist without constant outputs~\cite{dimcollapse},
and effective rank predicts downstream accuracy across runs of one
method~\cite{rankme}. TC-LeWM~\cite{tc} shows that SIGReg over whole LeWM
latents can suppress gripper dynamics despite preserved variance, and
regularizes centered residuals for a frozen encoder. Collapse metrics
therefore measure the feature distribution, but do not determine which
task-relevant variations a policy can use.

Predictive representations also support planning: DINO-WM plans with
patch features~\cite{dinowm}. Prediction accuracy alone can nevertheless
mislead planning~\cite{rcaux}. We instead study direct action prediction
from a compact pretrained JEPA, vary which visual
parameters receive imitation gradients, and test whether collapse
geometry predicts closed-loop success at the reach, lift and completion
stages.

\subsection{Adapting Predictive Representations}
Pretrained visual representations have been transferred to
manipulation~\cite{r3m}, and VC-1 studies
pretraining--adaptation interaction across embodied tasks~\cite{vc1}.
Dense features preserve spatial detail lost by a global
vector~\cite{vjepa21,patch}, while recent policies range from frozen
encoders to task-specific
adaptation~\cite{corp,vjpolicy,jam}. PSG-JEPA jointly tunes a
LeWM-style encoder and an OFT head~\cite{psg}, and uses probes to infer
executed actions from state pairs. Design-space studies of end-to-end
latent learning and compact latent policies examine intermediate
adaptation choices~\cite{e2e,lajepa}. These comparisons differ in inputs,
readouts, supervision, resets and checkpoint selection, making it
unclear where the gains come from.

To study how feature geometry relates to manipulation success, we
vary which visual layers can adapt while keeping the policy interface fixed.

\subsection{Action Decoding, Temporal Context, and Gripper Control}
Action chunking and diffusion policies predict command
sequences~\cite{act,diffusion}; JEPA policies couple action generation
with future prediction~\cite{policy,wam}, and JEPA Dots separates
language-dependent control from dynamics~\cite{dots}. MINERVA~\cite{minerva}
achieves high success rates on LIBERO using a network with very few
parameters, and our work partially draws on its action-head design.

Policies can also use recent observations and the initial gripper
state. Diffusion ReRoll, for example, uses the gripper state at
reset~\cite{reroll}. When a decoder learns to use both inputs together,
their individual effects on task success are difficult to measure.

\section{Method}
\begin{figure*}[t]
  \centering
  \includegraphics[width=.98\textwidth]{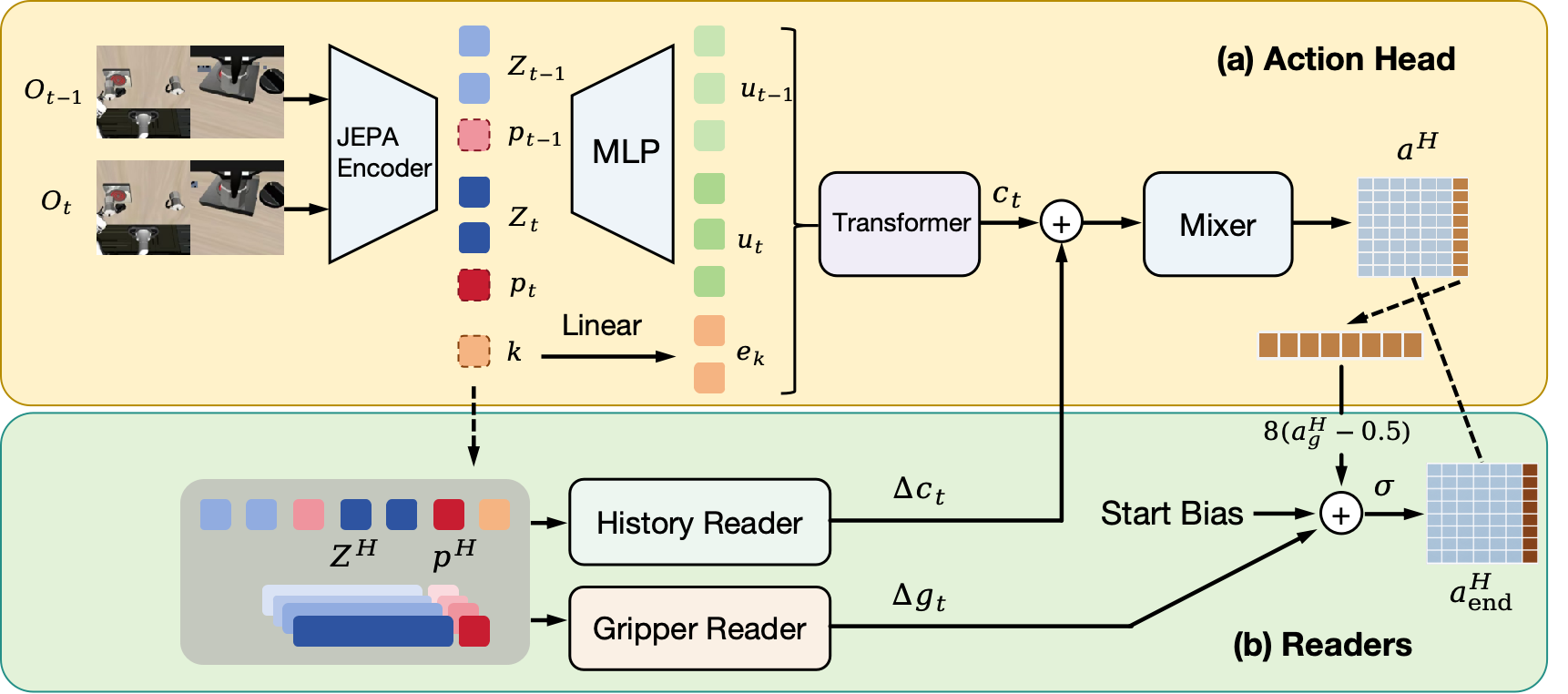}
  \caption{LIBERO policy architecture. (a) The frozen and fine-tuned policies
  start from the same pretrained JEPA encoder. The action head combines two
  visual observations, proprioception, and a task ID to predict eight commands.
  (b) With the base policy fixed, the history reader (H) adjusts the decoder
  condition $c_t$ and the gripper reader (G) corrects only the gripper channel
  (orange). The start bias applies only to the first chunk.}
  \label{fig:method}
\end{figure*}

\subsection{Shared Initialization and Policy Interface}
At control step $t$, we place the external and wrist images side by
side. A vision transformer~\cite{vit} and its class-token
projector form $E_\theta$. The resulting vector and proprioception
$p_t$ define the observation
\begin{equation}
 z_t=E_\theta\bigl(\operatorname{cat}_w(I_t^e,I_t^w)\bigr),
 \qquad o_t=[z_t;p_t].
\end{equation}
In LIBERO, $p_t$ contains end-effector position, axis-angle orientation,
and two finger positions. At each decision we use the latest two
consecutive control frames, duplicating the first at reset.

Our predictive initialization follows LeWorldModel and
PSG-JEPA~\cite{lewm,psg}. We predict the next embedding from a history
of observations and the actions between them. The pretraining loss is
\begin{align}
 \mathcal L_{\mathrm{pre}} &=
 \mathcal L_{\mathrm{pred}} + \lambda_{\mathrm{reg}} R
 + \lambda_{\mathrm{phys}}\mathcal L_{\mathrm{phys}},\\
 \mathcal L_{\mathrm{phys}} &=
 \lambda_{\mathrm{state}}\mathcal L_{\mathrm{state}}
 +\mathcal L_{\mathrm{act}}+\mathcal L_{\Delta}.
\end{align}
Here $\lambda_{\mathrm{reg}}$, $\lambda_{\mathrm{phys}}$, and
$\lambda_{\mathrm{state}}$ are scalar weights, and $R$ is the sketched
isotropic Gaussian regularizer
(\sigreg)~\cite{lejepa}. It measures the discrepancy of random
one-dimensional projections from a Gaussian reference. The three
physical heads regress single-frame state, actions between adjacent
latent pairs, and state differences across multiple lags.
This LeWM variant adds explicit action regression and compares
standardized end-effector positions and axis-angle coordinates one
coordinate at a time in place of the joint-angle changes of PSG-JEPA.
We discard the predictor and auxiliary heads for control.

\subsection{Task-Conditioned Action Head}
Two demonstrations can be equally far along yet require different
commands. For example, the direction of a reach depends on which bowl
the task specifies and how the gripper is moving relative to it.
Our base policy (Base) therefore supplies the target identity through
a task token and uses consecutive visual and proprioceptive observations
to capture motion. Both observation tokens share a layer normalization, linear
projection, and GELU map $f_o$. We embed the one-hot task ID $e_y$
separately. After adding learned positions $\Pi$, a transformer
$\mathcal T$ updates the three tokens.
\begin{align}
 T_t &= \big(f_o(o_{t-1}),f_o(o_t),W_y e_y\big)+\Pi,\\
 c_t &= P_c\big([\mathcal T(T_t)]_2\big),\qquad
 \widehat A_t^0=D_\psi(c_t).
\end{align}
An MLP $P_c$ maps the updated current token to the decoder condition.
The decoder modulates learned position queries through adaptive
normalization and alternating mixing across time and
channels~\cite{minerva,mixer,dit}. Each query corresponds to one
step in the chunk. The mixer predicts all $K=8$ arm and gripper
commands in parallel, so the transformer needs only the two
observation tokens and the task token.

Let $\varphi$ denote all parameters downstream of $z_t$ and
$\widetilde A_t^\star$ the normalized demonstration chunk. All
base policies use the behavior cloning (BC) loss
\begin{equation}
 \mathcal L_{\mathrm{BC}}(\theta,\varphi)=
 \mathbb E_t\!\left[\bigl\|
 \widehat A^0_t-\widetilde A^\star_t\bigr\|_1\right].
 \label{eq:bc}
\end{equation}
The $\ell_1$ loss is averaged over every predicted command.
By default, we fine-tune the action head and encoder end-to-end with
(\ref{eq:bc}) alone. We then vary which layers can adapt. The frozen
baseline fixes the ViT and its class-token (CLS) projector, including
their normalization statistics. Projector adaptation updates only the
projector. Last-block adaptation additionally updates the final ViT
block, and full fine-tuning updates all of $E_\theta$. In each setting,
the action head is trained jointly with the selected visual parameters.

\subsection{History and Gripper Readers}
We freeze the adapted base policy and add a history reader (H) and
a gripper reader (G) to form Base + H + G (Fig.~\ref{fig:method}). Both
read the four most recent decision snapshots. Each snapshot contains
the observation and normalized commands preceding decision $\ell<t$.
\begin{equation}
 m_\ell=[o_\ell;\widetilde A_{\ell-K:\ell-1}].
\end{equation}
We fill missing earlier commands with zeros and use demonstrated commands
when fitting the residuals. Each module $j\in\{H,G\}$ independently
projects $[o_{t-1};o_t;e_y]$ into a query $q_t^j$. Let
$\mathcal J_t$ denote the indices of available snapshots; the attention
readout is
\begin{align}
 v_{\ell,t}^j &= P_{kv}^j(m_\ell)+
 W_{\mathrm{age}}^j\,\phi(t-\ell),\\
 V_t^j &= (v_{\ell,t}^j)_{\ell\in\mathcal J_t},\qquad
 r_t^j = \operatorname{MHA}_j(q_t^j,V_t^j,V_t^j).
\end{align}
Here $\phi(\cdot)$ is a logarithmic age encoding.
H projects $r_t^H$ to a condition correction,
giving $\widehat A_t^H=D_\psi(c_t+\delta_t^H)$. G maps $r_t^G$
to gripper corrections, leaving arm commands unchanged.
Let $L_t^H$ denote the logit score of the base gripper component.
In LIBERO, G adds its residual and an episode-start bias:
\begin{equation}
 L_t=L_t^H+\delta_t^G+\mathbf{1}[t=0]\,b_{\mathrm{start}}.
\end{equation}
The gripper opens when $L_t\ge0$. Without history, H contributes
zero and G can retain its output bias.

In all 1,693 LIBERO demonstrations used for the main comparison,
the first eight commands call for an open gripper. This motivates
an extra training target for G at the first decision. We fit H using
(\ref{eq:bc}), freeze it, and fit G with binary cross-entropy on the
demonstrated gripper commands plus an equally weighted open target
on episode-start chunks. When fitting G alone, we
use the base controller's gripper prediction. In simulation, the policy
executes all eight commands before the next decision and clears history
at reset.

\begin{table*}[t]
\centering
\caption{Visual Adaptation on 40 LIBERO Tasks (Success in \%) and Feature Geometry on Demonstrations}
\label{tab:main}
\footnotesize
\setlength{\tabcolsep}{1.7pt}
\begin{tabular*}{\textwidth}{@{\extracolsep{\fill}}lrrrrrlrrrr@{}}
\toprule
Visual adaptation & Spatial & Object & Goal & Long & Mean $\pm$ SD & Ref. & $\Delta$ [95\% CI] (pp) & SIGReg $\downarrow$ & Rank & Action\\
\midrule
\multicolumn{11}{@{}l}{\emph{Three training seeds, primary evaluation seed. Last column gives the nearest-neighbor $R^2$ for the first action.}}\\
Frozen & 42.53 & 80.53 & 59.00 & 38.80 & 55.22\,\ensuremath{\pm}\,3.94 & -- & -- & 1.205 & 92.56 & 0.685\\
Projector & 70.00 & 87.33 & 78.47 & 41.60 & 69.35\,\ensuremath{\pm}\,3.24 & Frozen & +14.13 [9.22, 19.04] & 4.260 & 59.76 & 0.699\\
Last block + proj. & 71.40 & 94.80 & 82.53 & 48.73 & 74.37\,\ensuremath{\pm}\,1.80 & Projector & +5.02 [\ensuremath{-}4.95, 14.98] & 7.439 & 55.50 & 0.704\\
Full fine-tuning & 95.33 & 90.27 & 91.93 & 71.80 & \textbf{87.33}\,\ensuremath{\pm}\,\textbf{2.79} & Last block & +12.97 [1.72, 24.21] & 2.448 & 74.17 & 0.713\\
\midrule
\multicolumn{11}{@{}l}{\emph{Same policies, averaged over three evaluation seeds. Feature geometry is unchanged.}}\\
Frozen & 42.42 & 80.31 & 58.51 & 37.84 & 54.77\,\ensuremath{\pm}\,4.08 & -- & -- & -- & -- & --\\
Full fine-tuning & 94.98 & 90.29 & 91.29 & 70.73 & 86.82\,\ensuremath{\pm}\,2.73 & Frozen & +32.05 [16.53, 47.57] & -- & -- & --\\
\bottomrule
\end{tabular*}
\end{table*}

\section{Experiments}
\label{sec:protocol}
We evaluate one compact policy in four connected stages: (i) how visual
adaptation, feature geometry, and offline readouts relate to control,
(ii) where policies fail between contact and completion, (iii) which
action head and reader components account for the remaining gain, and
(iv) whether the full policy performs well on a physical Piper arm.

\subsection{Experimental Setup}
One policy covers all 40 known tasks in four LIBERO suites. Our
converted corpus contains 1,693 demonstrations. The four visual
adaptation settings share one pretrained ViT-Tiny encoder with
14-pixel patches. Predictive pretraining uses 90\% of sampled windows
for training and runs for 40 epochs. SIGReg uses 1,024 random
projections and 17 integration knots. Base policies use the full
demonstration corpus with aligned crops of the two images, percentile
arm normalization, and binary gripper targets. Policy training omits
near-zero action windows; evaluation uses center crops. Policies train
for 30 epochs. For residual fitting, we hold out whole episodes by task
and train on the remaining episodes. Unless stated otherwise, H and G are
each trained for five epochs.

We evaluate 50 official starts per task under the standard LIBERO
protocol. We train with three independent seeds.
The main comparison uses one primary evaluation seed. The endpoint,
SIGReg and reader comparisons use three evaluation seeds on the same
starts. We average tasks and evaluation seeds equally within each
training seed, report mean and sample SD, and provide pointwise 95\%
Student $t$ intervals based on three paired differences. These
intervals exclude pretraining variability and are only approximate
with three seeds.

\subsection{Visual Adaptation and Control}
\begin{table}[b]
\centering
\caption{Effect of Retaining SIGReg During Policy Adaptation}
\label{tab:geometry}
\small
\setlength{\tabcolsep}{2pt}
\begin{tabular*}{\columnwidth}{@{\extracolsep{\fill}}lrrr@{}}
\toprule
Metric & Frozen & BC + SIGReg & BC only\\
\midrule
SIGReg score $\downarrow$ & 1.205 & 1.121 & 2.448\\
Norm CV & 0.040 & 0.030 & 0.199\\
Lag--distance $\rho$ & 0.823 & 0.671 & 0.524\\
Progress $R^2$ & 0.970 & 0.968 & 0.961\\
First action $R^2$ & 0.685 & 0.709 & 0.713\\
\midrule
Success (\%) & 54.77\,\ensuremath{\pm}\,4.08 & 81.38\,\ensuremath{\pm}\,3.28 & 86.82\,\ensuremath{\pm}\,2.73\\
\bottomrule
\end{tabular*}
\end{table}

On the demonstration corpus, frozen vectors have effective rank 92.56
out of 192 (exponential entropy of normalized covariance eigenvalues).
Despite this variation, freezing limits mean success to 54.77\%
versus 86.82\% for joint fine-tuning across nine seed pairs
(Table~\ref{tab:main}). Of 40 tasks, 33 improve for all three training
seeds and 37 on average; the exceptions are \suite{} task 2 and Object
tasks 1 and 9. Visual adaptation therefore has a large effect on
control, but the benefit depends on which layers adapt.

\begin{figure*}[t]
  \centering
  \includegraphics[width=.98\textwidth]{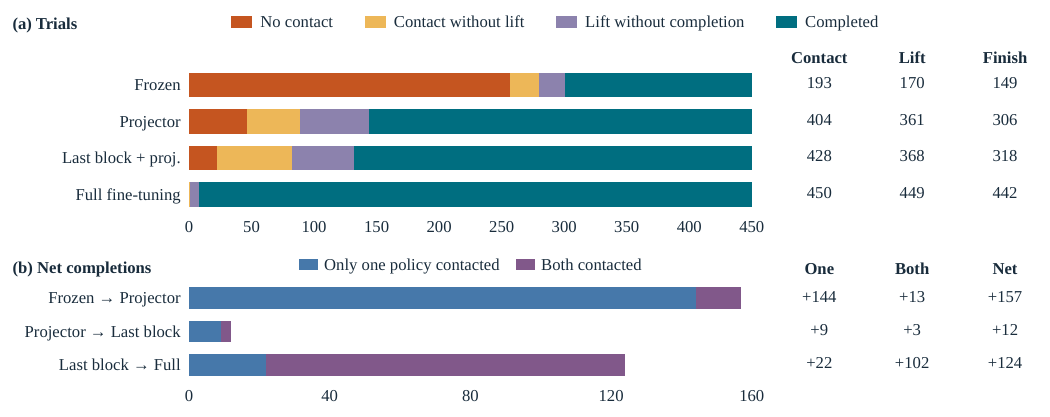}
  \caption{Spatial 0, 7 and 9, with 50 starts per task and three training
  runs at the primary evaluation seed. (a) Bars partition 450 trials per
  policy by the last milestone reached. Counts are cumulative.
  (b) Net change in completions over 450 matched pairs per comparison,
  grouped by whether one or both policies touched the target.}
  \label{fig:events}
\end{figure*}

\subsubsection{Adaptation Boundary}
At the primary evaluation seed, adapting the projector recovers 44.0\%
of the gap to full fine-tuning, and including the last block recovers
59.6\%. Full tuning adds another 12.97~pp on average; it trails
last-block adaptation on Object but leads on \suite{}.

We also compare two pretrained encoders using the same action head
and full fine-tuning protocol. At the primary evaluation seed, mean
success is 82.28\% with the LeWM checkpoint trained without physical
supervision and 87.33\% with our physically supervised checkpoint.

\subsubsection{Feature Geometry and SIGReg Retention}
We compute SIGReg scores with the same random projections and a fixed
set of demonstration decisions; lower scores indicate a closer Gaussian
match. The three frozen-policy runs share one encoder. In every seed,
success rises from frozen CLS features to projector, last-block and full
adaptation (Table~\ref{tab:main}). Discrepancy peaks at the last block,
where effective rank reaches its minimum. Full fine-tuning reaches a
mean SIGReg score of 2.448 and effective rank of 74.17, yet both criteria
still favor the frozen encoder.

We additionally test an orthogonal interface control that freezes the ViT
and replaces CLS with one learned query attending over non-CLS patch tokens
through four attention heads, while training the query, projector, and
action head. Across the same three training seeds and primary evaluation
seed, this patch-query control attains a lower SIGReg score than full
fine-tuning (2.167 vs 2.448) and a similar effective rank (72.24 vs 74.17),
yet its mean success is only 52.35\% versus 87.33\%. Because it changes both
the pooling interface and capacity (adds 148k trainable parameters over
projector-only adaptation), we treat it as an orthogonal control, not as a
fifth adaptation setting; global geometry summaries alone do not determine
control.

Does retaining SIGReg during action learning help control?
We fine-tune the full encoder and action head for 30 epochs
with BC alone or with an additional SIGReg term on the current
visual vectors. We keep its weight at the pretraining value of 0.09.
Table~\ref{tab:geometry} averages feature measures over the three
training runs and reports success across all nine seed pairs.
Retaining SIGReg lowers the mean discrepancy from 2.448 to
1.121, below the frozen value of 1.205. It also reduces the
coefficient of variation (CV) of feature norms and improves
progress prediction.

Yet success falls in all nine seed pairs, from 86.82\% to 81.38\%
on average. The largest drop occurs on Object, from 90.29\% to
77.53\%. Each training run declines in every suite after averaging
over evaluation seeds. The three runs lose 10.52, 2.97 and 2.85~pp
overall. The mean paired change is $-5.44$~pp, but its 95\% CI
includes zero ($[-16.36,5.47]$~pp).

\subsubsection{Demonstration Progress as an Offline Readout}
\label{sec:progress}
We average progress ($j/(n-1)$ at zero-based decision $j$ of $n$)
and first commands over ten nearest Euclidean neighbors in
other episodes of the same task. Progress $R^2$ spans just 0.961--0.970
versus 0.934 for pooled pixels. Frozen and projector features both
score 0.970 despite a 14.13~pp success gap.
From frozen to fully tuned features, mean within-episode Spearman
$\rho$ between time lag and feature distance falls from 0.823 to 0.524.
First-action $R^2$ ranks the four settings in the same order as
control success in all three training runs.

\subsubsection{Matched Action and Position Probes}
Each probe receives two frames of proprioception, a task ID, and zero,
frozen, or tuned visual vectors. Tuned encoders are paired with one
probe seed, with matched initialization and task-stratified folds. Probe
test episodes may have contributed to pretraining or policy fitting.

The action probes minimize arm mean absolute error (MAE) plus binary
gripper cross-entropy. Arm MAE is averaged equally over tasks, and a
switch requires crossing 0.5 in the correct direction at the exact step;
micro-F1 pools out-of-fold events within a seed.

For position, we encode demonstrations from Spatial 0, 7 and 9 and
sample decisions before first target contact. The target is the
displacement from the end-effector site to the bowl body origin in the
robot base frame. We minimize absolute error on standardized coordinates
and report Euclidean error in centimeters equally across tasks. Target
coordinates never enter the controller.

Fine-tuning lowers arm MAE from 0.1386 to 0.1296 and raises switch F1
from 0.1375 to 0.1828, while position error rises from 1.899 to
2.145~cm. The no-vision probe has the lowest position error (1.717~cm).
Still, the tuned probes detect only about one fifth of true switches.
Task identity and arm state may already constrain the offset, and the
small position dataset may hinder use of visual inputs.

Frozen policies contact the target in 150, 15, and 28 of 150 trials
on Spatial 0, 7 and 9, respectively. On the stove and cabinet tasks (7 and 9),
frozen features predict progress with $R^2$ of 0.980 and 0.968, yet
mean success across all nine seed pairs is only 5.78\% and 7.56\%;
fine-tuning raises success to 95.11\% and 96.00\%.

On the stove task, position probe error rises from 1.467 to 1.660~cm,
yet the mean distance at closure in the trajectories of
Fig.~\ref{fig:approach} falls from 35.7 to 7.0~cm. We measure this
distance immediately before the first close command following an open
command. The probe error uses expert states, whereas the distance uses
policy trajectories.
On these demonstrations, fine-tuning improves action prediction
even as position error increases.

\begin{table*}[t]
\centering
\caption{Action Heads and Readers on LIBERO. The PSG-JEPA baseline uses different image processing.}
\label{tab:heads}
\small
\begin{tabular*}{.99\textwidth}{@{\extracolsep{\fill}}lrrrrrr@{}}
\toprule
Policy & Policy epochs & Spatial & Object & Goal & \suite & Mean $\pm$ SD\\
\midrule
OFT head & 30 & 87.82 & 84.91 & 88.98 & 70.62 & 83.08\,\ensuremath{\pm}\,4.15\\
Flow matching head & 30 & 84.51 & 94.44 & 80.56 & 65.02 & 81.13\,\ensuremath{\pm}\,3.24\\
\base & 30 & 94.98 & 90.29 & 91.29 & 70.73 & 86.82\,\ensuremath{\pm}\,2.73\\
\base{} + H & 30 + 5 & 94.29 & 91.13 & 93.71 & 76.31 & 88.86\,\ensuremath{\pm}\,3.45\\
\base{} + G & 30 + 5 & \textbf{95.11} & 96.20 & 91.47 & 74.53 & 89.33\,\ensuremath{\pm}\,0.41\\
\base{} + H + G & 30 + 5 + 5 & 94.27 & \textbf{97.24} & \textbf{93.96} & \textbf{80.69} & \textbf{91.54}\,\ensuremath{\pm}\,\textbf{1.16}\\
\midrule
PSG-JEPA baseline & 30 & 81.44 & 81.60 & 77.31 & 61.56 & 75.48\,\ensuremath{\pm}\,4.41\\
\bottomrule
\end{tabular*}
\end{table*}

\subsection{Failure Analysis from Contact to Completion}
\label{sec:contact}

We next ask whether visual adaptation changes where failures occur
along the trajectory. We replay the four CLS policies on three tasks
that specify a black bowl by location, checking outcomes against the
original evaluations. Contact requires the gripper to touch the target
bowl; stable lift requires the bowl to rise at least 3~cm for three
consecutive control steps. We use completion to denote final task
success. Every completion includes a stable lift, and every stable lift
follows contact. We ignore contacts with distractors.

With frozen vision, most failures occur before contact: 257 of 301
never reach the bowl (Fig.~\ref{fig:events}). Projector adaptation raises
contacts from 193 to 404 and completions from 149 to 306, showing that
its gain is mainly in contact acquisition. Adding the last
block raises contacts to 428, but 60 fail to lift and 50 lift without
completing, yielding 318 completions; it therefore changes the
bottleneck little. Full tuning reaches 450 contacts, 449 stable lifts
and 442 completions. Only one contact fails to lift, and seven stable
lifts remain incomplete.

To determine which starts account for these gains, we pair trials by
training run, task and initial state. Within each contact group we
subtract successes lost from successes gained, while pairs in which
neither policy touches the bowl contribute zero. From frozen vision to
projector adaptation, 144 of 157 net additional completions (91.7\%)
come from pairs in which only one policy makes contact. Adding the
last block yields a small net gain of 12 completions over 450 pairs.
From last-block to full tuning, 102 of 124 net additional completions
(82.3\%) come from pairs in which both policies make contact. Both
dominant patterns have the same direction in all three training runs.

In the 428 shared-contact pairs for the last comparison, stable lifts
rise from 368 to 427 and completions from 318 to 420; full tuning
alone succeeds in 108 pairs and last-block tuning alone in six. In
relative terms, stable lifts increase from 86.0\% to 99.8\% of these
pairs and completions from 74.3\% to 98.1\%. Thus, once both policies
reach the bowl, full tuning improves both lifting and completion. This
shift in failure structure is not captured by SIGReg discrepancy or
effective rank, which summarize feature geometry rather than where
control fails. Matching the initial states still allows different
approach angles and contact poses, so the comparison cannot isolate
the effect of post-contact control alone.

\subsection{Action Head and Policy Components}
\label{sec:system}
\subsubsection{Action Head and Training Budget}
With the same encoder initialization and 30 training epochs, Base
(17M parameters) averages 86.82\% success across nine seed pairs,
compared with 83.08\% for OFT-style regression~\cite{oft} (58M)
and 81.13\% for flow matching~\cite{flow} (83M). Both paired 95\%
intervals for the mean advantage of Base include zero
($[-6.81,14.29]$ and $[-9.06,20.44]$~pp, respectively).
Table~\ref{tab:heads} reports the full per-suite results for these
policies and the reader variants.

Training H and G for five epochs each yields a paired gain over Base of
$+4.72$~pp (95\% CI $[0.48,8.95]$).
All ten long-horizon tasks improve, while Spatial drops by 0.71~pp.

To test a smaller policy, we reduce the transformer width to 256.
The resulting policy has 11.4M parameters at inference, including
the visual encoder and both readers, and achieves 91.40\% success
in a single matched run.

To separate reader gains from additional training, we restore Base at
epoch 30, train ten more epochs, and evaluate at the primary evaluation
seed. Continuing Base from 30 to 40 epochs lowers success in every
run, with the mean falling from 87.33\% to 83.53\%, whereas adding H and G
trained for five epochs each reaches 91.22\%. The 7.68~pp gap combines a
3.80~pp decline for Base
and a 3.88~pp gain for H+G. Matching epochs leaves computation and
optimizer steps unequal.

\begin{table*}[t]
\centering
\caption{Effects of Initial Gripper Opening and History on LIBERO}
\label{tab:interventions}
\small
\begin{tabular*}{.99\textwidth}{@{\extracolsep{\fill}}lrrrrrrl@{}}
\toprule
Policy and intervention & Spatial & Object & Goal & \suite & Mean (\%) & $\Delta$ (pp) & By run (pp)\\
\midrule
Base, original & 95.33 & 90.27 & 91.93 & 71.80 & 87.33 & -- & --\\
Base, open first chunk & 95.33 & 96.20 & 91.93 & 75.80 & 89.82 & +2.48 & +0.60, +5.15, +1.70\\
\midrule
H+G, own recent history & 93.87 & 97.27 & 93.27 & 80.47 & 91.22 & -- & --\\
H+G, empty history & 95.20 & 96.07 & 91.93 & 75.67 & 89.72 & \ensuremath{-}1.50 & \ensuremath{-}2.85, \ensuremath{-}0.45, \ensuremath{-}1.20\\
H+G, other demonstration & 93.60 & 96.27 & 93.00 & 78.33 & 90.30 & \ensuremath{-}0.92 & \ensuremath{-}0.65, \ensuremath{-}0.35, \ensuremath{-}1.75\\
\bottomrule
\end{tabular*}
\end{table*}

\subsubsection{Reader Interventions and Full-Data Check}
In Table~\ref{tab:interventions}, each block holds weights fixed and
reports changes relative to its first row. We average success over
6,000 trials per condition and list changes by training run.
The full policy opens the gripper throughout its first chunk in all
6,000 trials. We impose the same opening rule on the original 30-epoch
base while keeping the first observation and arm commands fixed.
Opening alone recovers 149 of the 233 additional successes, or
64\% of the combined H+G gain at the primary evaluation seed. The
remaining 1.40~pp includes both readers and their training.

Emptying history costs 1.50~pp overall and 4.80~pp on \suite{},
but improves Spatial by 1.33~pp. Replacing up to four earlier
snapshots with those from another demonstration of the same task
costs 0.92~pp overall and 1.57~pp on the prespecified Object and
\suite{} subset, below our 3~pp criterion for episode-specific
history. The first action changes later observations, so the
effects need not add.

\begin{figure*}[t]
\centering
\includegraphics[width=.99\textwidth]{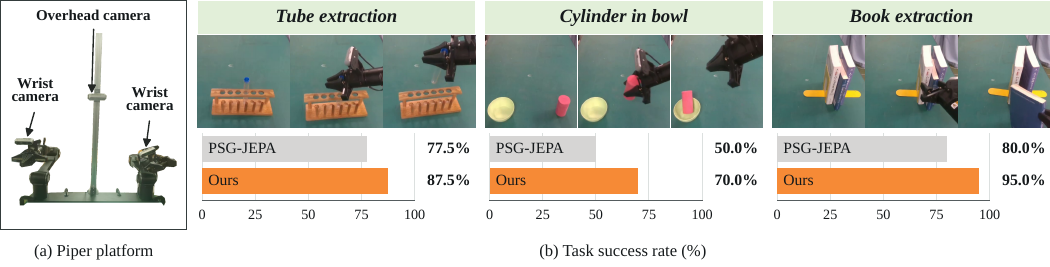}
\caption{(a) Piper platform photograph with background removed and
cameras labeled. (b) Three cropped overhead frames per task in time
order. The tube clears the rack and then slips after the last frame
shown. Bars include all 40 starts per system and task; Ours
denotes the full policy (Base + H + G).}
\label{fig:piper}
\end{figure*}

As a full-data check, we rebuilt all 2,000 demonstrations by rendering
both views before each action and retrained the predictive model
and base policy once. With H and G trained for five epochs each, this checkpoint
achieves 94.88\% mean success across the three evaluation seeds, with
consistent results across all four suites.

Training the history reader for 20 epochs and the gripper reader for five yields 95.25 ± 0.26\% success across three reader seed pairs on the same base policy.

\subsection{Physical Manipulation on Piper}
\label{sec:piper}
The right arm lifts a tube clear of its rack, places a red cylinder
in a green bowl, or pulls a book from between two upright books
(Fig.~\ref{fig:piper}). Both systems train from scratch on the same
30 curated demonstrations per task. Using overhead and wrist images
together with robot state, each predicts joint commands and a continuous
gripper width.

Both systems use 40 epochs of predictive pretraining and 30 of joint
adaptation. The PSG-JEPA baseline~\cite{psg} uses separate views
and an OFT decoder. Our policy combines the two views, uses the
task-conditioned action head, and trains H and G for five epochs each.
On Piper, the gripper reader learns a continuous width correction with
smooth $L_1$ loss and a bias for the first chunk. The binary gripper
rule applies only in simulation. We pair trials by task and arm start,
using both measured and interpolated starts, with a 60-second limit
per trial. We count one operator judgment per system and start.
For 15 matched pairs, we use the rerun outcome for the affected
system (five placements and ten book extractions).

Our policy completes 35/40 extractions, 28/40 placements and
38/40 book trials versus 31/40, 20/40 and 32/40 for PSG-JEPA.
Overall success is 101/120 (84.2\%) versus 83/120 (69.2\%),
a gain of 15.0~pp.
Only our policy succeeds in 27 pairs, and only PSG-JEPA succeeds in
nine (two-sided exact McNemar $p=0.0039$).

In four of PSG-JEPA's eight failed book extractions, the gripper
stayed closed at the start and could not grasp the book. We observed
no such failure with our policy. The gripper reader adjusts the
opening width at the start, but the systems also differ in how they
process images and decode actions. We therefore cannot attribute
this difference to the gripper reader alone.

\section{Discussion and Limitations}
Preventing collapse did not make our features ready for control.
Neither SIGReg discrepancy nor effective rank ordered policies
by success. Retaining SIGReg during fine-tuning improved both
Gaussian matching and progress prediction, yet reduced success
in each run. First-action $R^2$ was more informative than progress
$R^2$ in our comparison (Section~\ref{sec:progress}). Because the
neighbors come from training demonstrations, it remains unclear
whether this measure can guide policy selection on new tasks.

Why might a closer Gaussian match fail to improve control?
SIGReg measures the distribution of features across observations.
It does not specify which states should be close in feature
space. In the bowl task, a small shift of one finger across the
rim can change the next command from closing the gripper to
moving the arm. A policy could therefore track progress accurately
yet fail to distinguish states that require different actions.

Closed-loop trials reveal where policies differ. Most net additional
completions over last-block tuning occur on starts where both policies
touch the bowl. At the primary evaluation seed, opening the gripper
in the first chunk recovers 64\% of the reader gain. Removing history
has its largest cost on long-horizon tasks.

These conclusions hold for one in-domain initialization, fixed
cameras, a single visual vector, known task IDs and a shared training
configuration. Frozen geometry reflects the whole pretraining
objective, not SIGReg alone. Which layers to fine-tune may depend
on the task, and partial fine-tuning may require different training
settings. We did not test low-rank adaptation~\cite{lajepa}.
Neither the full-data run nor the Piper comparison replicates the
boundary study, and grasp geometry and recovery remain open.

\section{Conclusion}
Neither Gaussian matching nor effective rank ordered our four policies
by control success. On the analyzed tasks, paired trials indicate that
projector adaptation mainly affects contact, whereas full adaptation
mainly improves completion after contact. Our compact task-conditioned
policy with history and gripper readers reached 91.54\% on 40 LIBERO
tasks and 101/120 trials on three Piper tasks.

\section*{Acknowledgment}
The authors utilized OpenAI Codex and DeepSeek to improve the clarity and readability of the manuscript and to assist with code development. All intellectual contributions remain solely those of the authors.

\end{document}

%% file: byline.tex
\hypersetup{pdfauthor={Kunyi Tang, Shupei Gong, Haojie Zhang, Jing Wang, Shuailong Mou, Jun Wu, Qiuguo Zhu}}
\author{Kunyi~Tang$^{1}$, Shupei~Gong$^{1}$, Haojie~Zhang$^{1}$,
Jing~Wang$^{1}$,
Shuailong~Mou$^{1}$, Jun~Wu$^{1}$ and Qiuguo~Zhu$^{*1}$%
\thanks{\raggedright $^{1}$The authors are with the Robotics \& Machine Intelligence Lab,
Institute of Cyber-Systems and Control, Zhejiang University,
\mbox{Hangzhou 310027, China.}}%
\thanks{\raggedright $^{*}$Corresponding author: Qiuguo Zhu
(\href{mailto:qgzhu@zju.edu.cn}{qgzhu@zju.edu.cn}).}%
\thanks{\raggedright Project website:
\href{https://oionus.github.io/brc}{https://oionus.github.io/brc}.}}